\documentclass[11pt,letterpaper]{article}
\usepackage[T1]{fontenc}
\usepackage[margin=0.87in]{geometry}
\usepackage{array}
\usepackage{booktabs}
\usepackage{tabularx}
\usepackage[numbers,sort&compress]{natbib}
\usepackage[hidelinks]{hyperref}
\title{When to Make, Take, or Wait: A Level 3 Research Design for Fixed-Income Market Making and Short-Horizon Risk Taking}
\author{Yunfan Zhao}
\date{December 2026}
\hypersetup{pdftitle={When to Make, Take, or Wait: A Level 3 Research Design for Fixed-Income Market Making and Short-Horizon Risk Taking},pdfauthor={Yunfan Zhao}}
\begin{document}

\maketitle
\begin{abstract}
A short-horizon price forecast leaves a trading desk with three choices: post a limit order, trade immediately at someone else's price, or wait. We propose a paired experiment in U.S. Treasury futures to measure whether individual order events improve that decision relative to aggregate depth. Cash Treasuries provide a rates counterpart, and spot foreign exchange and commodities motivate transfer tests. In a controlled simulation, observing queue state adds 0.0129 ticks per opportunity under the specified low-delay inputs, after entry fees and before exit, hedging, funding and inventory costs. A duration-based calculation using 11,592 corporate-bond fund holdings illustrates residual curve risk after a parallel-rate hedge. Public FX and futures samples demonstrate feed ingestion and expose limits to identifying passive fills. Historical strategy profitability remains unmeasured.
\end{abstract}
\section*{One forecast, three decisions}
Suppose a Treasury futures book shows a bid of 100 and an offer of 101, measured in ticks. A tick is the smallest allowable price step. The midpoint is 100.5. You expect the midpoint to rise 0.45 ticks over the next second. Buying immediately costs half a tick relative to the midpoint, plus fees, so a correct forecast may still be worth passing on. You can instead join the bid at 100. That saves the spread, provided someone sells enough contracts to reach your order. A sell wave that reaches you may also move the price down. Your forecast for all opportunities and your forecast for opportunities that actually fill can therefore differ.

\begin{quote}Making means supplying liquidity by posting an order. Taking means consuming liquidity that is already available. A market-making policy earns compensation for supplying liquidity and manages the inventory it acquires. A directional policy deliberately takes exposure when the expected price move justifies its cost. Both can use the same forecast.\end{quote}
The research question is whether individual order events improve action choice after accounting for fills, fees, delay and inventory. Dealer models tie spreads to inventory and information. Modern market-making studies test those trade-offs in order books \cite{ref1,ref2,ref3,ref4,ref5,ref6}. Our empirical design compares order-level and aggregate inputs built from the same event stream, then separately measures how alternative fill assumptions change reported P\&L. The present evidence tests feasibility and the mechanisms. It leaves the economic magnitude in real markets open.

\newpage
\section*{Cash flows and rate exposure}
A bond is a loan with a schedule of payments. A conventional Treasury note pays coupons and returns principal at maturity. A zero-coupon bond pays only at maturity. Discounting the promised payments gives a present value. When the market demands a higher yield, those payments are worth less today. The clean price excludes accrued coupon interest. The dirty price includes it and determines settlement cash before fees. A basis point is 0.01 percentage points.

A yield curve describes how yields vary by maturity. DV01 measures the size of a dollar price change for a one-basis-point rate move. We quote it as a positive magnitude for a long, fixed-rate position, so a rate increase gives a loss at first order. Key-rate DV01 measures sensitivity to shifts at specific parts of the curve. Convexity describes how sensitivity changes as rates move. For a corporate bond, CS01 measures sensitivity to credit-spread changes with reference rates held fixed. The credit spread compensates for several risks, including credit and liquidity. The bid--offer spread is the gap between tradable prices. The duration and curve literature explains how to measure rate exposures \cite{ref7,ref8,ref9,ref10,ref11,ref12}.

\subsection*{Where liquidity comes from}
A Treasury futures contract is a standardized obligation traded on an exchange. For a deliverable contract such as the 10-year Treasury note future (ZN), its effective rate exposure depends on the deliverable basket and often on the cheapest-to-deliver security. The conversion factor adjusts delivery pricing across eligible securities. The cash--futures basis depends on the cash price, futures price, financing and delivery economics. Its variation creates risk even after a local DV01 hedge. BrokerTec provides a venue for benchmark cash Treasuries. Treasury market studies motivate testing order flow and liquidity jointly with futures and cash quotes \cite{ref13,ref14,ref15,ref16,ref17}.

Corporate bonds often trade through requests for quote (RFQs), streams or basket trades. In an RFQ a client specifies the bond, side and size. A dealer can quote, adjust size or pass. A client selling to the dealer increases dealer inventory. A client buying reduces it. A quote starts with fair value and adjusts for the expected cost of inventory, hedge, financing, liquidation and adverse selection. A stale trade can inform fair value. An executable price and size determine realizable exits. Dealer-market research distinguishes the effects of search, transacting by auction and price transparency \cite{ref18,ref19,ref20,ref21}.

\begin{quote}A dealer already long a bond can move both bid and offer lower to reduce the appeal of selling to the dealer and increase the appeal of buying from it. Widening the spread typically discourages activity on both sides. A buy-side strategy faces the same inventory economics when it supplies liquidity on an exchange.\end{quote}
\newpage
\section*{From messages to an observable market}
Level 1 shows the best bid and offer. Level 2 adds displayed quantity at successive price levels. Level 3, or market by order, identifies individual displayed orders and provides updates as they arrive, change or leave. A bid showing ten contracts can contain one order of ten or several orders totaling ten. Under price--time priority, seeing which displayed orders cancel before yours changes your estimate of the quantity ahead of you. Other priority rules require their own allocation logic. Use the feed specifications, queue-value models and order-event models to check the reconstruction \cite{ref22,ref23,ref24,ref25,ref26,ref27}.

Reconstruct by venue, instrument and session. Start from a documented snapshot. Apply messages in venue order, reconcile resets and corrections, and validate against independently provided aggregate depth. Keep exchange event time and collector receipt time separate. Exchange time describes market sequence. Receipt time approximates when a strategy could see the event. The simulator places orders at estimated exchange arrival time, uses the appropriate priority rule and applies cancellations after their own delay. A fill can occur while a cancellation is in flight. Position changes follow fill reports. Private order acknowledgements and the public tape are different records.

\subsection*{Two matched comparisons}
First vary only the information passed to the policy. Start from the same feed, derive its Level 2 view, and compare a touch-only baseline, an aggregate-depth model, and an order-level model. Use the same evaluation dates, candidate decisions, order limits, simulator, fees and hedge model. This isolates the measured value of richer inputs within the shared simulator. Second, hold the policy fixed and vary replay assumptions, from a simple trade-through rule to venue-aware queue replay and conservative bounds. This shows how much estimated P\&L depends on fill mechanics. Check hidden liquidity, implied orders, partial fills and feed gaps. Prior studies explain why matching assumptions, order placement and timing matter \cite{ref28,ref29,ref30,ref31}.

\subsection*{A spot FX ingestion check}
The public Cboe London CAD/JPY sample included 2,000 order-message rows and two trade prints \cite{ref32,ref33}. A replay that resets on contiguous snapshot batches found 55 snapshot batches, one removal of an unseen order and eight locked or crossed states among 852 two-sided sampled states. Neither print passed the one-second markout check with a sufficiently recent pre-trade quote. Cboe order removals combine trades and cancellations, so a separate matching-engine trade file and coverage checks are essential. This sample demonstrates parser behavior and limitations. The CME vendor fixture decoded four additions for E-mini S\&P 500 futures and joined the instrument definition. It verifies file plumbing for later FICC data.

\newpage
\section*{What the models predict}
Use three outcomes for each decision time. First, forecast the signed change in midpoint over 100 milliseconds, one second and five seconds. Second, estimate the probability that a passive order at a stated price and size fills before expiry. Third, estimate its signed price change conditional on filling, measured from the order decision midpoint to a fixed endpoint for action comparisons. For execution diagnostics, also report the signed fill-to-future markout, which answers how favorable the price was after an actual fill. Pick a primary horizon before opening the final sample. The others reveal how quickly information decays.

Start with zero drift, the midpoint, and microprice, a midpoint tilted toward the smaller displayed side. Add signed trade flow and order-flow imbalance from additions, cancellations and depletion. Price-discovery and trade-sign studies motivate lagged peer features and careful treatment of inferred trade direction \cite{ref34,ref35,ref36,ref37,ref38,ref39}. Test price and liquidity context, visible queue age, cancellation rates, and position relative to the best price. For rates, include lagged moves in adjacent futures and cash Treasuries. A related instrument is usable only when its quote would have arrived in time. For cross-instrument ranking, normalize within contemporaneously tradable peers using tick value, volatility or risk units. For action valuation, map the score back to ticks or dollars.

\subsection*{What would count as an improvement?}
Compare an interpretable regularized linear model with staged additions for related-market inputs, a regularized nonlinear ranker or blend, and market-state interactions. Fit normalization, screening and state thresholds inside each fold. Ridge, boosting and DeepLOB motivate the baselines. Kernels, graph aggregation and context-aware prediction suggest extensions for sparse books or related contracts \cite{ref40,ref41,ref42,ref43,ref44,ref45,ref46}. Use rank correlation to test ordering where a meaningful peer set exists. Use prediction error for signed moves and reliability plots or Brier score for fill probabilities. Score post-fill outcomes by queue and regime. Probability scoring and active-learning results motivate checking calibration and whether extra labels help near action thresholds \cite{ref47,ref48,ref49}. Ranking quality can improve while turnover, fees or adverse selection erase the gain. Keep the forecast fixed when comparing execution buffers.

\subsection*{What the holdout must protect}
Use date-ordered development and locked test periods. Exclude training labels whose outcomes overlap the evaluation interval, including fill and hedge horizons. Use chronological coverage checks for contract rolls and outages. Estimate paired differences across common days using day blocks or a serial-dependence adjustment. Report uncertainty by horizon, asset, session and volatility state, with particular attention to scheduled news and liquidity shocks. An already inspected period is a retrospective check. Reserve fresh days and disclose material model search. Dependence-aware inference and data-snooping diagnostics inform this evaluation \cite{ref50,ref51,ref52,ref53,ref54,ref55,ref56}.

\begin{quote}The prediction should answer what the market might do. The trading decision should answer whether a feasible order at that price and size is worth sending.\end{quote}
\newpage
\section*{Value each action in the same units}
At a common horizon, calculate the economic value of making, taking and waiting in dollars per opportunity. For a buy, making earns the difference between the decision midpoint and the bid plus the signed future midpoint move conditional on filling. Multiply by fill probability, and deduct costs in the states where they occur. Taking starts by paying the opposite spread concession and uses the expected price move at the executable arrival and size. Waiting has zero immediate trade payoff, with a possible continuation value in a sequential policy. Subtract incremental inventory, hedging and liquidation costs consistently. A sell reverses signs. Use executable exit prices for round-trip economics. Decision-focused optimization studies motivate testing policy value and checking results across risk buckets \cite{ref57,ref58,ref59,ref60}.

\par\textbf{Maker value = P(fill) \ensuremath{\times} E[price concession + signed move \ensuremath{-} costs \textbar{} fill].}
\par\textbf{Taker value = E[signed move \ensuremath{-} spread cost \ensuremath{-} fees \ensuremath{-} hedge and exit costs].}
For a one-tick spread, a 0.50-tick concession and 0.05-tick fee leave a maker 0.45 ticks before the conditional price move and other costs. A move of \ensuremath{-}0.65 ticks conditional on filling flips that payoff to \ensuremath{-}0.20 ticks per fill. With a 25\% fill probability the expected loss is 0.05 ticks per opportunity. An unconditional forecast can miss this entirely.

\subsection*{Controls and accounting}
Compare static quoting, inventory-aware quoting, signal-only taking and the combined policy under the same risk caps and market opportunities. Use an entry threshold large enough to cover costs and a separate exit threshold to reduce flipping. For a parent order with a fixed mandate, vary urgency, venue and order type within the mandate. A time-weighted schedule spreads size across time. A volume-weighted schedule follows a volume forecast. Implementation shortfall compares fills, fees and the opportunity cost of unfilled size against the decision price. An arrival-price benchmark begins later and separates the decision-to-desk delay. Execution research supplies benchmarks for urgency, impact and trading costs \cite{ref61,ref62,ref63,ref64,ref65,ref66}.

Maintain an event ledger with order decision, arrival, fills, position, cash, hedge and exit. Break net P\&L into entry concession, price movement, hedge P\&L, fees, funding and exit effects, then reconcile the components to cash and ending marks. Avoid charging spread and slippage twice. Report net P\&L per opportunity and per unit of risk, fill and completion rates, markouts, turnover, inventory tails, drawdown and participation. Show break-even fees and delays. For a capital-normalized daily series, report exposure, volatility and Sharpe with sample length and dependence-aware uncertainty. A thinly marked bond book can appear artificially smooth.

\newpage
\section*{Simulated policies and outcomes}
This experiment ran in a cloud compute environment using 100 simulated days, 1,000 opportunities per day and seed 21817. The simulation script in the ancillary files reproduces Table 1. Each opportunity is a one-unit buy or a wait. Quiet and fast states occur with equal probability. Each has a front and back queue state, also equally likely. A policy with aggregate information observes the market state but pools the two queues. The order-level policy observes both states. The policies use the specified conditional means to choose the highest-value action. They share the same random draws, fees and outcomes. Each simulated opportunity is marked independently. Limit-order models motivate the benchmark policies \cite{ref67,ref68,ref69}. Sequential allocation and structured policy models suggest extensions for managing inventory and attention across contracts \cite{ref70,ref71,ref72}.

The one-tick spread implies half a tick of price concession or cost. The maker fee is 0.05 ticks and the taker fee 0.15. With low delay, unconditional expected price changes are 0.45 ticks in quiet conditions and 0.95 in fast conditions. Fill probabilities are 0.65 at the front and 0.25 at the back. Conditional mean moves for the front and back are \ensuremath{-}0.15 and \ensuremath{-}0.65 ticks in quiet conditions, and \ensuremath{-}0.35 and \ensuremath{-}0.85 in fast conditions. The higher-delay sensitivity lowers the direct forecast by 0.25 ticks, multiplies fill probabilities by 0.75 and makes conditional moves 0.20 ticks worse. This is a stress on model inputs, with no mapping to a particular number of microseconds.

\begin{center}\small
\begin{tabularx}{\linewidth}{@{}Xrr@{}}
\toprule
\textbf{Policy} & \textbf{Low delay} & \textbf{Higher delay} \\ \midrule
Static maker & 0.0271 & \ensuremath{-}0.0474 \\
Taker only, with wait & 0.1523 & 0.0259 \\
Aggregate information & 0.1882 & 0.0259 \\
Order-level information & 0.2010 & 0.0375 \\
Order-level minus aggregate & 0.0129 & 0.0116 \\
\bottomrule
\end{tabularx}
\par\smallskip Table 1. Simulated ticks per opportunity after entry fees, marked at the horizon. These payoffs omit exit, funding, hedging, impact and inventory costs.
\end{center}
Under low delay, the order-level policy trades fewer opportunities successfully than the aggregate policy (66.4\% versus 72.7\%) but earns more in the simulation. It skips quiet opportunities at the back of the queue. Approximate paired 95\% simulation intervals are [0.0121, 0.0137] and [0.0104, 0.0128] ticks for the two delays. These intervals measure Monte Carlo error under the chosen inputs. The structural advantage is built into the assumed link between queue position and outcomes. A real-data result could be smaller, zero, or reversed when the richer model must estimate that link under changing conditions.

\newpage
\section*{A rates hedge can leave curve and credit exposure}
The October 30, 2026 USIG fund holdings snapshot supplies prices and bond characteristics for 11,592 usable USD fixed-income holdings. In a cloud compute environment, we multiplied portfolio-value weights by reported duration and scaled the total to USD 1 million. Assigning each position's duration exposure to its maturity bucket gives proxy DV01s of USD 103, 164 and 348 for under 5, 5--10 and over 10 years. This is a maturity-bucket approximation. A full curve-risk calculation would bump individual curve points and reprice cash flows.

\begin{center}\small
\begin{tabularx}{\linewidth}{@{}Xrr@{}}
\toprule
\textbf{Scenario (short / middle / long)} & \textbf{Unhedged} & \textbf{Middle-bucket hedge} \\ \midrule
Parallel rise (+10 / +10 / +10 bp) & \ensuremath{-}\$6,147 & \$0 \\
Steepener (\ensuremath{-}5 / 0 / +10 bp) & \ensuremath{-}\$2,968 & \ensuremath{-}\$2,968 \\
Middle rises (0 / +10 / 0 bp) & \ensuremath{-}\$1,640 & +\$4,508 \\
\bottomrule
\end{tabularx}
\par\smallskip Table 2. First-order USD changes per USD 1 million. The illustrative hedge has all its offsetting rate sensitivity in the middle bucket. Figures exclude credit, convexity, carry, execution and basis.
\end{center}
For liquid rates, compare one futures hedge with multiple maturities. Convert each hedge instrument to dollar sensitivity, account for contract lots, cheapest-to-deliver and conversion factors, and charge hedge latency, spread, fees, margin and basis changes. Paying fixed in an interest-rate swap can reduce long rate exposure. Credit index protection or a credit ETF can reduce broad spread exposure while leaving issuer, basis and liquidity risk. Curve and hedge estimates can use covariance shrinkage. CDS and repo research helps frame the residual credit, funding and exit exposures \cite{ref73,ref74,ref75,ref76}.

\subsection*{Exchange strategies and corporate RFQs}
USIG is suitable for a risk example and for simulations on realistic bond characteristics. The earlier USIG quote exercise simulated all quote markups, acceptances and rewards. A corporate-bond policy study needs point-in-time security terms plus actual inquiries, quotes, outcomes and hedge prices. TRACE transactions can help estimate marks but omit rejected quotes and the opportunity set. In RFQ research, label explicit losses, time-outs and no-trade outcomes separately. Measure profit conditional on winning and check overlap, meaning whether the historical policy ever offered prices near those proposed by the new one. With adequate logs, compare a direct outcome model, propensity weighting and a doubly robust estimate. Balance-based evaluation is another candidate for logged quotes. Unobserved confounding and thin overlap still limit identification \cite{ref77,ref78,ref79,ref80,ref81,ref82,ref83}.

\newpage
\section*{Empirical test and limits}
Run full sessions first in ZN and neighboring Treasury maturities, with BrokerTec cash Treasuries on common dates. Compare futures-to-cash price discovery under observable arrival times. For FX, pair CME euro futures (6E) with Cboe EUR/USD spot, accounting for funding, forward points, venue fragmentation and timestamp limits. FX order-flow and funding studies motivate these controls \cite{ref84,ref85,ref86,ref87}. For commodities, use WTI crude (CL) or gold (GC) futures and test transfer separately on a physical cash order book such as EPEX continuous intraday power. Storage and delivery shape commodity futures. Power delivery windows and gate closure matter for executable spot quotes \cite{ref88,ref89,ref90,ref91}. EPEX power is a separate market transfer test. It provides no matched cash hedge for CL or GC.

Compute the primary statistic as the paired difference in daily net P\&L per eligible decision between Level 3 and Level 2 policies at the same inventory and participation limits. Show fees, latency, queue assumptions and participation sensitivity. Treat unjoinable data, unmodeled liquidity and spot trade-linkage gaps explicitly. Estimate uncertainty using whole-day blocks spanning normal and stressed sessions. Automatic transfer is a hypothesis. Transfer learning, decision-language models and pretrained allocation policies motivate a test against venue-specific fitting \cite{ref92,ref93,ref94,ref95}. Communication and agent orchestration suggest ways to coordinate contract-level models \cite{ref96,ref97,ref98}. Use announcement windows as a separate stress stratum \cite{ref99,ref100}. Require held-out gains at realistic costs, controlled tails and a replay audit before deployment. If any of these fail, the result can still identify the instrument, queue or time scale where the strategy breaks.

The completed USIG and feed checks establish what the available inputs can support. The controlled simulation demonstrates a testable mechanism. Conclusions about profitability or transfer across FICC markets require full-session historical order events and venue-specific executions.

\section*{Use of generative AI}
OpenAI Codex was used to draft and revise the manuscript, develop the pilot simulation and diagnostics, and prepare references and LaTeX source.
\clearpage
\begingroup\small
\setlength{\parskip}{0pt}
\setlength{\bibsep}{3pt}
\interlinepenalty=10000

\endgroup
\end{document}